\documentclass[conference]{IEEEtran}
\usepackage[T1]{fontenc}
\usepackage[utf8]{inputenc}
\usepackage{amsmath,amssymb,amsthm}
\usepackage{booktabs}
\usepackage{array}
\usepackage{float}
\usepackage{graphicx}
\usepackage{url}
\usepackage[hidelinks]{hyperref}
\hypersetup{pdftitle={Checking the Statistics Before the Sum: A Statistics-Aware Fault Check for One-Shot Federated Ridge Classification}, pdfauthor={Saqib Hussain Bangash}, pdfsubject={Federated learning, Byzantine robustness, time series classification}, pdfkeywords={federated learning, time series classification, ridge regression, MiniRocket, Byzantine robustness, sufficient statistics}}
\usepackage{microtype}
\newtheorem{proposition}{Proposition}
\newfloat{algorithm}{t}{loa}
\floatname{algorithm}{Algorithm}

\begin{document}

\title{Checking the Statistics Before the Sum:\\
A Statistics-Aware Fault Check for One-Shot\\
Federated Ridge Classification}

\author{\IEEEauthorblockN{Saqib Hussain Bangash}
\IEEEauthorblockA{FAST NUCES, Islamabad, Pakistan\\ i257634@isb.nu.edu.pk}}

\maketitle

\begin{abstract}
MiniFed2RC trains a federated time series classifier in one step: every client sends ridge sufficient statistics, and the server simply adds them up. That sum is exact for the agreed features, but a faulty client can scale its matrices, flip its labels, or send a Gram matrix that no bounded features could produce, and there is no later round to wash the damage out.

This paper puts a statistics-aware check in front of the sum. It first asks whether the matrices could exist, using feasibility conditions for bounded MiniRocket features, including positive semidefiniteness. It then asks whether they resemble the other clients' statistics, comparing class-conditional feature means and off-diagonal Gram correlations against robust medians. A joint layer also checks that the two matrices fit together through Schur feasibility and the class-count bound. A leave-one-client-out (LOCO) layer then asks whether each client's labels agree with a model trained from the other eligible clients, using only the submitted statistics. Clients are kept at full weight, downweighted, or rejected with a recorded reason, without requiring the number of faulty clients.

On 21 UCR datasets that played no part in developing the final check (ten clients, five seeds, 20\% faulty), the base check reached 66.90\% accuracy across the five primary attack conditions, against 65.63\% for a Krum adaptation, 65.45\% for spectral filtering, and 67.30\% for an oracle that knew which clients to remove. With no faulty clients, it lost only 0.12 to 0.30 points. On 15 further untouched datasets, the joint layer flagged no honest client (0/2,250) and lifted the primary five attacks from 72.84\% to 74.00\%, close to the 74.46\% oracle. On eight further untouched datasets with both IID and non-IID partitions, adding LOCO improved accuracy against a joint-aware attacker from 88.34\% to 90.22\%, against a 91.05\% oracle, and also improved accuracy against a LOCO-aware attacker from 89.86\% to 90.21\%. The same defence also performed strongly at 20, 50, and 100 clients and on multivariate UEA features, where non-IID label flip reached 71.08\% against a 71.09\% oracle.
\end{abstract}


\section{Introduction}

Most federated learning is a conversation. Clients train, the server averages, and the process repeats for many rounds \cite{mcmahan2017communication}. Fed2RC does something much simpler for time series classification \cite{casella2026fed2rc}. The clients agree on ROCKET or MiniRocket features \cite{dempster2020rocket,dempster2021minirocket}. Each client then sends two ridge statistics: a Gram matrix of its features, and a matrix linking those features to its one-hot labels. The server adds everything up and solves one ridge problem. For the agreed features and the same regularisation, the answer is exactly what centralised training on the pooled features would give.

The simplicity is the attraction, and also the risk. There is no next round to dilute a bad contribution. Matrices twenty times too large go straight into the sum. Wrong labels go straight into the solution. A fabricated Gram matrix does something worse: it changes the geometry of the ridge problem itself.

The usual Byzantine-robust tools were not built for this. Krum \cite{blanchard2017krum}, coordinate medians and trimmed means \cite{yin2018byzantine}, and spectral filtering \cite{shejwalkar2021manipulating} were designed mainly for gradients or model updates. They treat a client's contribution as an anonymous vector. Ridge statistics are not anonymous. MiniRocket proportion-of-positive-values (PPV) features lie in $[0,1]$, so a genuine Gram matrix must be symmetric and positive semidefinite (PSD), its diagonal is bounded by the sample count, its entries must respect Cauchy--Schwarz, and the row sums of the feature--label matrix must lie in a range set by the Gram diagonal and the sample count. A generic aggregator checks none of this.

Algebra alone is not enough either. Flip every label and the matrices are still perfectly possible; they just describe the wrong classes. A diagonal Gram matrix can be PSD while looking nothing like the Gram matrix of real MiniRocket features. So the check needs a statistical side as well: do this client's class means look like the other clients' class means, and do its Gram correlations look like theirs? Where the evidence is moderate, the client is downweighted rather than removed.

The defence keeps the one-shot structure. It changes only the weight given to each client's statistics before the same ridge problem is solved.

I study the method on MiniFed2RC with $K=924$ features. The work proceeded in stages, and I keep those stages separate because they carry different weight as evidence. Adaptive failures on 24 development datasets exposed first a missing PSD check and then the need to inspect Gram off-diagonals. The headline test then used 21 separate datasets, chosen by a size rule and untouched while the final check was developed. A joint $A$+$B$ layer came later and was tested on 15 further untouched datasets. A LOCO layer was then added to test label agreement against the other eligible clients and evaluated against joint-aware and LOCO-aware attackers, including 14 further never-used datasets. Finally, two scope checks asked whether the finished defence travels: to larger federations of 20, 50, and 100 clients on seen development data, and to multivariate features on 14 UEA datasets. Nothing was retuned for those scope checks.

The main contributions are as follows.
\begin{enumerate}
\item A statistics-aware fault check for one-shot federated ridge aggregation. It combines feasibility conditions, including PSD, with statistical checks of class means and Gram correlations, followed by a joint $A$+$B$ layer based on Schur feasibility and the class-count bound, and a server-computable LOCO excess-loss layer. It needs no faulty-client count, can downweight instead of removing, and records a reason for every flag.
\item An evaluation that keeps development, confirmation, and scope apart. The base check reaches 66.90\% on the 21 confirmatory datasets against a 67.30\% oracle, losing 0.12 to 0.30 points when nobody is faulty. The joint layer improves the primary five attacks from 72.84\% to 74.00\% on 15 further untouched datasets, with no honest joint flags observed. On eight untouched datasets with both IID and non-IID partitions, LOCO improves the joint-aware-attacker result from 88.34\% to 90.22\% and the LOCO-aware-attacker result from 89.86\% to 90.21\%, against a 91.05\% oracle. The same frozen base + joint defence also stays close to the oracle at larger $N$ and reaches 71.08\% under non-IID multivariate label flip, against a 71.09\% oracle.
\item A clear explanation for each decision. Feasibility, PSD, class-mean, Gram-correlation, joint, and LOCO checks identify different kinds of faulty statistics, so every downweighting or rejection carries a specific recorded reason.
\end{enumerate}

\section{Related Work}

ROCKET features reached federated time series classification through FROCKS, which used kernel selection and weight averaging \cite{casella2024frocks}, and DROCKS, which moved the idea to a decentralised ring \cite{casella2026drocks}. Fed2RC and MiniFed2RC take the exact route instead: aggregate the ridge statistics themselves \cite{casella2026fed2rc}. MiniFed2RC is the version used here. Clients average their MiniRocket bias terms, compute PPV features, and send the two ridge matrices. Related one-shot ideas include local ridge statistics for heterogeneous federated learning in Fed3R \cite{fani2024fed3r}, one-shot aggregation more generally \cite{guha2019oneshot}, and exact ridge recovery with differential privacy and dropout \cite{alsulaimawi2026oneshot}. The gap I address is specific: plaintext feasibility and consistency checks for bounded-feature, one-shot ridge statistics. Quan and Montana also study constructed PSD ridge probes with one-hot moments \cite{quan2026probing}.

Krum, medians, trimmed means, and spectral filtering are the standard ways to limit Byzantine clients \cite{blanchard2017krum,yin2018byzantine,shejwalkar2021manipulating}. Other defences lean on server data or on training history \cite{cao2021fltrust,karimireddy2021history}. Neither signal exists here: the server has no labelled root set, and MiniFed2RC gives it exactly one set of statistics per client. Label skewness can bias robust aggregation \cite{bao2024boba}, and plausible adaptive attackers require defence-aware testing \cite{roux2025byzantine}; both shape the evaluation below.

Secure aggregation hides individual contributions \cite{bonawitz2017secure}, and RoFL and ACORN prove norm bounds on hidden updates \cite{lycklama2023rofl,bell2023acorn}. Those proofs do not test PSD, Gram correlations, or whether $A$ and $B$ fit together. This method inspects the submitted matrices so that it can ask those algebraic and statistical questions directly.

\section{Setting and Threat Model}

Client $i$ holds a feature matrix $Z_i\in[0,1]^{n_i\times K}$ and one-hot labels $Y_i\in\{0,1\}^{n_i\times C}$. It sends
\begin{equation}
A_i = Z_i^{\mathsf T}Z_i, \qquad B_i = Z_i^{\mathsf T}Y_i,
\end{equation}
together with its sample count $n_i$ and class counts. The exact server forms $A=\sum_i A_i$ and $B=\sum_i B_i$, then solves $W=(A+\lambda I)^{-1}B$. Following the upstream implementation, each column of $W$ is normalised before prediction. The defence experiments fix $\lambda=1$ for every method, so ``exact'' there means exact for $\lambda=1$. That is a deliberate deviation from Fed2RC's federated $\lambda$ selection, which only the reproduction test in Section~\ref{sec:experiments} uses.

The MiniRocket bias phase is assumed correct. Attacks begin after all clients share the same $K=924$ features, and they change $A_i$ or $B_i$. The server sees the individual matrices, has no labelled validation data, and does not know how many clients are faulty. Krum, the spectral baselines, and the trimmed mean are given the true faulty count under attack, and a 20\% budget when there is no attack, because their usual forms need a count. That is generous to the baselines, and it is meant to be.

Enrolment counts are fixed and authenticated in the main setting. Label-flip attacks keep the enrolled class counts, so they are scored with pre-flip denominators. Two stress tests deliberately vary the reported counts to measure that separate condition.

The adaptive attackers know the checks, thresholds, fixed correlation pairs, correct clients' statistics and counts, and their own data. Colluding clients choose their attack jointly. They do not see test data or test labels.

\section{Method}

\begin{figure*}[t]
\centering
\includegraphics[width=0.98\textwidth]{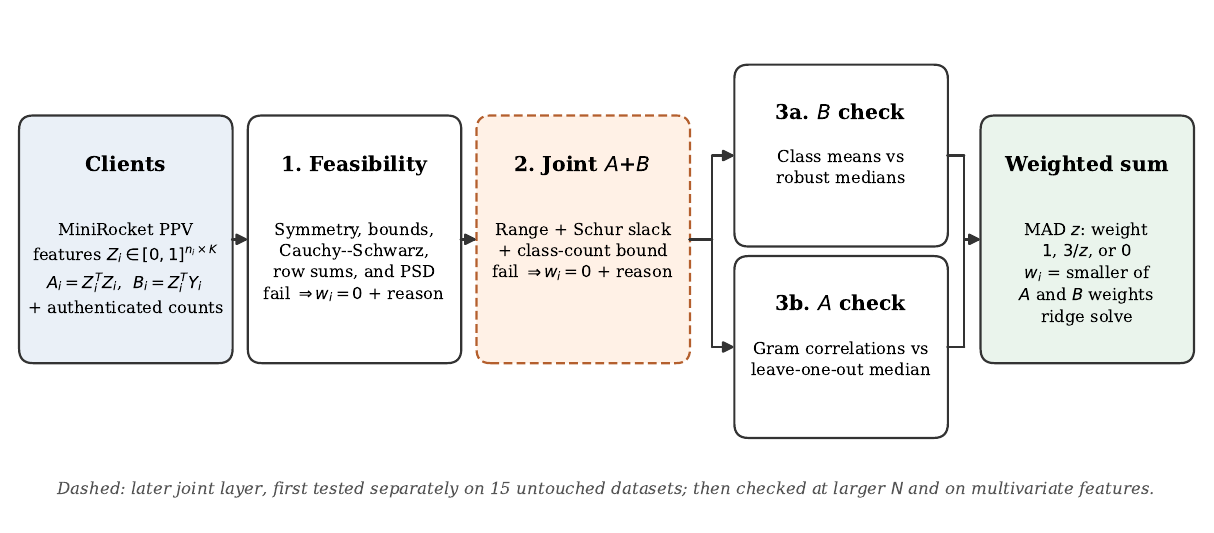}
\caption{The check before the sum. Feasibility and PSD ask whether a client's matrices could exist at all. The two statistical checks ask whether they resemble the other clients' statistics, and moderate evidence downweights rather than removes. The dashed joint $A$+$B$ layer came later: it was first tested separately on 15 untouched datasets, then checked at larger $N$ and on multivariate features without retuning.}
\label{fig:method}
\end{figure*}

The server gives each client a weight in $[0,1]$ and then solves the weighted ridge problem. Statistics that fail feasibility, PSD, or (when it is enabled) the joint check receive weight zero. The two statistical checks can reject a client or reduce its weight. Figure~\ref{fig:method} shows the flow, and Algorithm~\ref{alg:check} gives the exact steps. The base method is feasibility, PSD, and the two statistical checks. The joint and LOCO layers were added later and evaluated separately, so I mark them clearly wherever they appear: results described as ``base'' include neither, ``base + joint'' excludes LOCO, and ``base + joint + LOCO'' includes all layers.

\subsection{Feasibility and PSD}

The first question is the simplest: could these matrices have come from bounded features at all?

\begin{proposition}[Necessary conditions]
\label{prop:feas}
Let $Z_i \in [0,1]^{n_i \times K}$, let $Y_i \in \{0,1\}^{n_i \times C}$ have one-hot rows, and let $A_i = Z_i^{\mathsf T} Z_i$, $B_i = Z_i^{\mathsf T} Y_i$, $d = \operatorname{diag}(A_i)$, and $s = B_i \mathbf{1}$. Then (i) $A_i$ is symmetric and PSD; (ii) $0 \le d_j \le n_i$ for every $j$; (iii) $0 \le (B_i)_{jc} \le n_i$ for every $j$ and $c$; (iv) $|(A_i)_{jk}| \le \sqrt{d_j d_k}$ for every $j$ and $k$; and (v) $d_j \le s_j$ and $s_j^2 \le n_i d_j$ for every $j$.
\end{proposition}

\textit{Proof sketch.} Write $z_j$ for column $j$ of $Z_i$. Symmetry is immediate and $v^{\mathsf T} A_i v = \lVert Z_i v \rVert^2 \ge 0$, giving (i). Since $d_j = \lVert z_j \rVert^2$ sums $n_i$ terms in $[0,1]$, (ii) follows. Each entry of $B_i$ sums entries of $Z_i$ over the rows of one class, giving (iii). Condition (iv) is Cauchy--Schwarz. One-hot rows give $s = Z_i^{\mathsf T}\mathbf{1}$, so $s_j$ sums the entries of $z_j$; $z^2 \le z$ on $[0,1]$ gives $d_j \le s_j$, and Cauchy--Schwarz with the all-ones vector gives $s_j^2 \le n_i d_j$. \hfill$\square$

A failure beyond the tolerances below shows something definite: the matrices cannot have come from bounded features and one-hot labels with the enrolled count $n_i$.

The proposition is exact; the implementation, of necessity, is not. Asymmetry is flagged when $\lVert A_i-A_i^{\mathsf T}\rVert_F > 10^{-4}(\lVert A_i\rVert_F+10^{-9})$. The diagonal and $B$ ranges allow $-10^{-6}$ below zero and a $10^{-4}$ relative excess above $n_i$. The Cauchy check, with $d$ clipped at zero, counts entries violating (iv) by more than a $10^{-4}$ relative and $10^{-6}$ absolute allowance, and rejects only if more than 0.1\% of the $K^2$ entries violate it, at least 854 entries at $K=924$. The row-sum check flags a feature when $s_j<d_j-10^{-4}n_i-10^{-6}$ or $s_j^2>n_i\max(d_j,0)(1+10^{-4})+10^{-6}$, and uses the same 0.1\% rule over features. At $K=924$ that rule gives no slack at all: one feature is already about 0.108\% of the features, so a single violation beyond tolerance rejects the client.

Only clients passing all of this reach the PSD check. The server symmetrises $A_i$, computes all eigenvalues with a dense solver, and rejects when $\lambda_{\min}(A_i) < -10^{-6}\operatorname{tr}(A_i)$. No correct client was PSD-flagged in the recorded final-method runs. The margin is not huge, though: in the development test the worst correct value was $-2.44\times10^{-7}$ of the trace, only about fourfold inside the threshold. Below, ``passed feasibility'' means passed these implemented tests.

Feasibility also caps client scale: $\operatorname{tr}(A_i)\le Kn_i$ up to tolerance and $B_i$ entries are at most $n_i$, so scale is tied to enrolled size.

\begin{algorithm}[t]
\caption{Server-side check before the sum}
\label{alg:check}
\footnotesize
\textbf{Require:} $A_i,B_i$ from each client; authenticated $n_i$ and class counts $n_{ic}$; fixed set of 8,192 off-diagonal pairs; $\lambda$.\\
\textbf{Ensure:} weights $w_i\in[0,1]$ with reasons, and the ridge solution from the weighted sum.
\begin{enumerate}
\item For each client, test symmetry and Proposition~\ref{prop:feas} (ii) to (v) with the stated tolerances. On any failure set $w_i=0$ and record the named failure.
\item For clients that pass, reject with reason \texttt{psd} if the smallest eigenvalue of symmetrised $A_i$ is below $-10^{-6}\operatorname{tr}(A_i)$.
\item \textbf{Joint layer (when enabled).} Reject with a joint reason if the range, Schur slack, or class-count conditions of Section~\ref{sec:jointmethod} fail. Let $S$ be the clients still at full weight. In the base method, $S$ is taken after step 2.
\item \textbf{$B$ scores.} For each class with at least five clients in $S$ reporting $n_{ic}\ge3$, take the coordinatewise median of the class means $B_{i,:c}/n_{ic}$. Score a client in $S$ by its mean distance to those class medians for which it also has $n_{ic}\ge3$, divided by $\sqrt{K}$; a client with no such class is unscored.
\item \textbf{$A$ scores.} If $|S|\ge5$, form each Gram correlation profile on the fixed pairs, zero where a diagonal entry is zero. Score each client by the root mean square distance to the coordinatewise median profile of the other clients in $S$.
\item For each score set with at least five scored clients, let $m$ be the median score and $g=1.4826\times$MAD. If $g>10^{-12}$, set $z_i=(x_i-m)/g$ and give weight $0$ if $z_i>5$, $3/z_i$ if $3<z_i\le5$, else $1$, recording the reason.
\item \textbf{LOCO layer (when enabled).} For each eligible client, compute the class-normalised excess loss of Section~\ref{sec:locomethod} against the client-excluded defended-weight ridge model from the other eligible clients (weights from the earlier federation-level checks). Apply the same median/MAD rule ($z>5$ reject, $3<z\le5$ weight $3/z$) to obtain a LOCO weight and reason.
\item Take $w_i$ as the smallest of the $A$, $B$, and LOCO weights, keeping feasibility, PSD, and joint rejects at zero. Return $W=(\sum_i w_iA_i+\lambda I)^{-1}\sum_i w_iB_i$, columns normalised, with the weights and reasons.
\end{enumerate}
\end{algorithm}

\subsection{The two statistical checks}

Feasibility catches impossible matrices. It cannot catch wrong labels, because wrong labels produce perfectly possible matrices. What a label attack does move is the feature mean attached to each class, and that is what the $B$ check watches. For class $c$, client $i$ has mean $B_{i,:c}/n_{ic}$ when $n_{ic}\ge3$. If at least five clients that passed the hard checks report the class, the reference is the coordinatewise median of their means, including the client being scored. A client's $B$ score is its mean distance over the classes that have a reference and for which it reports $n_{ic}\ge3$, divided by $\sqrt{K}$. A client with no such class is unscored, and the check flags nobody unless at least five clients receive a score. A high score is not proof of misconduct. Small clients are noisy, and noise looks like distance.

The $B$ check, in turn, cannot see a fabricated Gram matrix when $B$ looks plausible. That is the $A$ check's job. For a fixed set of 8,192 off-diagonal feature pairs, chosen once with seed 20261216 and known to the adaptive attacker, the server computes the correlations $r_{jk}=A_{i,jk}/\sqrt{A_{i,jj}A_{i,kk}}$, with $r_{jk}=0$ when either clipped diagonal entry is zero. Working with correlations removes the algebraic effect of sample size and per-feature scale, although sample size still enters through noise and zero diagonals. Each client's correlation profile is compared with the coordinatewise median profile of the other clients that passed the hard checks, and the $A$ score is the root mean square distance. The check runs only when at least five clients passed.

Both score sets are then treated the same way. With $m$ the median score and MAD the median absolute deviation, $z_i=(x_i-m)/(1.4826\,\mathrm{MAD})$. A client is rejected when $z_i>5$, given weight $3/z_i$ when $3<z_i\le5$, and left at one otherwise. If $1.4826\,\mathrm{MAD}\le10^{-12}$ the check flags nobody. The thresholds $3$ and $5$ are empirical. They were fixed before the confirmatory test and not tuned on it, and $z_i$ is not a significance level.

The median references use the clients that passed the hard checks. At ten clients with two faulty clients, every recorded reference retained a correct-client majority.

\subsection{The joint \texorpdfstring{$A$+$B$}{A+B} layer}
\label{sec:jointmethod}

The checks so far look at $A_i$ and $B_i$ largely separately. Genuine statistics must also fit together, and that fit is testable. Under exact authenticated class counts $n_{ic}$, three things must hold: $\operatorname{range}(B_i)\subseteq\operatorname{range}(A_i)$; the matrix $\operatorname{diag}(n_{ic})-B_i^{\mathsf T}A_i^{\dagger}B_i$ is PSD; and $0\le (B_i)_{jc}\le n_{ic}$ for every entry. For symmetric PSD $A_i$, the first two are equivalent to PSDness of the joint Gram matrix. This is Albert's generalised Schur characterisation \cite{albert1969conditions}: standard linear algebra, not new mathematics. The contribution here is only its problem-specific integration and evaluation.

The layer adds a hard rejection for statistics whose $A$ and $B$ cannot have come from one dataset with those class counts. Several natural attacks break exactly that fit, which makes the layer valuable in practice.

For reproducibility, the implementation is as follows. The code casts $A_i,B_i$ to float64, symmetrises $A_i$, and takes its full dense eigendecomposition. With $S=\max(\operatorname{tr}(A_i),\lambda_{\max})$, it retains only signed eigenvalues $\lambda_j>10^{-5}S$ (none if $S\le0$), with eigenvectors $Q_r$ and $\Lambda_r=\operatorname{diag}(\lambda_j)$. This truncated pseudoinverse never inverts discarded or negative directions. The range statistic is $\rho=\lVert B_i-Q_rQ_r^{\mathsf T}B_i\rVert_F^2/(10^{-5}Sn_i)$, or, if $S\le0$ or $n_i=0$, $\rho=0$ when $B_i=0$ and $\infty$ otherwise. The truncated Schur term is $G=(Q_r^{\mathsf T}B_i)^{\mathsf T}\Lambda_r^{-1}(Q_r^{\mathsf T}B_i)$, symmetrised, with $G=0$ if nothing is retained. Restricting to classes with $n_{ic}>0$, with $D=\operatorname{diag}(n_{ic})$ and $G_+$ the matching submatrix, the slack statistic is $\sigma=\lambda_{\min}(D^{-1/2}(D-G_+)D^{-1/2})$.

A client is joint-rejected, at weight zero before the statistical checks and outside their median references, if any entry of $A_i$ or $B_i$ is non-finite or the eigendecomposition fails, if $\rho>10$, if $\sigma<-0.02$, or if any $(B_i)_{jc}<-10^{-6}$ or $(B_i)_{jc}>n_{ic}(1+10^{-4})+10^{-6}$. The range and slack tolerances are pre-stated floors, locked on development honest clients before any attack was run. The base thresholds were left unchanged.

\subsection{The leave-one-client-out layer}
\label{sec:locomethod}

The joint layer can still pass statistics that are internally consistent but carry plausible wrong labels. The LOCO layer asks a different question: do this client's labels agree with what the other eligible clients imply? For eligible client $i$, the server forms the defended-weight ridge model from the other eligible clients,
\begin{equation}
W_{-i}=\left(\sum_{j\ne i} w_jA_j+\lambda I\right)^{-1}\sum_{j\ne i}w_jB_j,
\end{equation}
using the weights from the earlier checks and $\lambda=1$. The exclusion is exact at the ridge-model stage: client $i$'s own $A_i$ and $B_i$ do not enter $W_{-i}$. It is not a fully independent leave-one-out pipeline, because the weights $w_j$ were computed beforehand at federation level, and some of their reference medians and MAD scales include client $i$. I therefore describe LOCO as a client-excluded ridge evaluation using previously computed defence weights. No extra client message or server validation set is needed, because the loss of the submitted statistics under $W_{-i}$ is computable from $A_i$ and $B_i$. For output column $c$, with $w_c$ the corresponding column of $W_{-i}$, the class loss is
\begin{equation}
L_{ic}=w_c^{\mathsf T}A_iw_c-2w_c^{\mathsf T}B_{i,:c}+n_{ic}.
\end{equation}
For classes present at client $i$, let $r_{ic}=L_{ic}/n_{ic}$. The federation expectation $E_c$ is the count-weighted mean of $r_{jc}$ over all eligible clients $j$ reporting class $c$, including client $i$ itself; each $r_{jc}$ is evaluated under that client's own excluded model $W_{-j}$. Including $i$ gives every client the same reference for class $c$, at the cost of slightly attenuating an unusually large $r_{ic}$, since $i$ pulls $E_c$ toward itself in proportion to its class count. The LOCO score is the class-normalised excess loss
\begin{equation}
s_i=\frac{1}{n_i}\sum_{c:n_{ic}>0} n_{ic}(r_{ic}-E_c).
\end{equation}
Class normalisation prevents a client from looking unusual only because it carries a different class mix. Scores are converted to robust median/MAD $z$ values over eligible clients, with the same frozen rule as the other statistical checks: reject when $z_i>5$, use weight $3/z_i$ when $3<z_i\le5$, and otherwise keep weight one. The final weight is the minimum of the earlier weight and the LOCO weight. If fewer than five clients are eligible or the MAD is at most $10^{-12}$, LOCO takes no action. Every LOCO downweighting or rejection is recorded with its reason.

\section{Experiments}
\label{sec:experiments}

\subsection{Base reproduction, datasets, and provenance}

Before testing any defence, I checked that the implementation itself was faithful. On 12 large UCR datasets (Crop, ElectricDevices, FordA, FordB, HandOutlines, MelbournePedestrian, NonInvasiveFetalECGThorax1 and 2, PhalangesOutlinesCorrect, StarLightCurves, TwoPatterns, Wafer), with four IID clients, $K=924$, five seeds, and the upstream federated $\lambda$ selection, it reached 89.30\% mean accuracy against 89.23\% upstream, with every dataset within 0.3 points. The defence results below therefore start from a reproduction that matches.

The defence experiments use the official train and test splits of the UCR 2018 archive \cite{dau2019ucr}. Missing values become zero, short rows are zero-padded, and features come from sktime MiniRocket with client biases averaged. What matters most here is which datasets were allowed to influence the method, so let me lay that out once, clearly.

The development set is 24 datasets with 400 to 999 training series. This is where the method was built: adaptive failures there led to the PSD check and then to the correlation check. The confirmatory set is all 21 untouched datasets with 250 to 399 training series, fixed by that size rule before evaluation. Table~\ref{tab:datasets} lists both. The fault-ratio, scale, baseline, count, and shift tests came later, under a protocol frozen before they were run. Every dataset in them had been seen before, the confirmatory ones included, and the large 12 are development data. Those tests add conditions, not untouched data, with nothing tuned; overlapping cells re-ran with zero accuracy difference.

The joint layer has its own provenance. A frozen metadata-only rule took datasets never used before, with 100 to 249 training series, for which all 15 exact ten-client partitions (five seeds; IID, $\beta=0.5$, $\beta=0.1$; minimum client five) succeed within the existing 20,000-attempt cap. That gave 15 of 29 datasets in the band: ACSF1, FacesUCR, Fish, GesturePebbleZ1 and Z2, Haptics, InlineSkate, InsectWingbeatSound, MixedShapesSmallTrain, OSULeaf, Phoneme, Plane, SmoothSubspace, Trace, and Worms. The other 14 were excluded only for partition failure, which is a feasibility selection and limits generality. Clients there were smaller, with a median of 13 samples. GesturePebble is a related pair, MixedShapesSmallTrain is a variant of a used dataset, and FacesUCR may be related to the used FaceAll. Excluding the latter two left the primary joint gain at $+1.09$ points, and grouping the GesturePebble pair gave $+0.89$.

The two scope checks came last, each under a protocol frozen before its outcomes were seen, with the defence and all thresholds unchanged. The larger-federation check reused the 12 large seen development datasets at $N=20$, $50$, and $100$. The multivariate check used 14 UEA datasets, described in Section~\ref{sec:multivariate}. Both are scope evidence: they show whether the finished defence travels, not fresh confirmation of the headline claim.

\begin{table*}[t]
\caption{Datasets for the base defence evaluation. The confirmatory set was not used while the final check was developed. The 15 joint-layer datasets and the 14 multivariate datasets are named in the text.}
\label{tab:datasets}
\centering
\footnotesize
\begin{tabular}{@{}p{0.16\textwidth}p{0.80\textwidth}@{}}
\toprule
Confirmatory (21) & Adiac, AllGestureWiimoteX, AllGestureWiimoteY, AllGestureWiimoteZ, Computers, CricketX, CricketY, CricketZ, EOGHorizontalSignal, EOGVerticalSignal, Earthquakes, LargeKitchenAppliances, MedicalImages, MiddlePhalanxTW, RefrigerationDevices, ScreenType, SemgHandGenderCh2, SmallKitchenAppliances, SyntheticControl, WordSynonyms, Yoga. \\
Development (24) & ChlorineConcentration, DistalPhalanxOutlineAgeGroup, DistalPhalanxOutlineCorrect, DistalPhalanxTW, ECG5000, EthanolLevel, FaceAll, FiftyWords, MiddlePhalanxOutlineAgeGroup, MiddlePhalanxOutlineCorrect, MixedShapesRegularTrain, PLAID, ProximalPhalanxOutlineAgeGroup, ProximalPhalanxOutlineCorrect, ProximalPhalanxTW, SemgHandMovementCh2, SemgHandSubjectCh2, ShapesAll, Strawberry, SwedishLeaf, UWaveGestureLibraryAll, UWaveGestureLibraryX, UWaveGestureLibraryY, UWaveGestureLibraryZ. \\
\bottomrule
\end{tabular}
\end{table*}

Unless stated otherwise, runs have ten clients, five seeds, and 20\% faulty clients. IID partitions shuffle each class. Non-IID draws per-class Dirichlet proportions with $\beta=0.5$, and severe skew uses $\beta=0.1$, redrawing if any client has fewer than five samples at $N=10$, $50$, and $100$, or fewer than ten at $N=20$. Results average IID and $\beta=0.5$ unless stated. Intervals use 5,000 bootstrap resamples of datasets, and wins count datasets. Detection means weight exactly zero. Faulty indices depend only on seed, fraction, and client count, so the same clients recur across attacks, distributions, and the shift minority; seeds are not independent replicates of client identity.

\subsection{Attacks and shift conditions}
\label{sec:attacks}

Five main attacks keep the authenticated counts. \textbf{Scale} multiplies $A_i$ and $B_i$ by 20. \textbf{Gaussian} replaces both with independent normal entries of standard deviation $\operatorname{tr}(A_i)/K$. \textbf{Label flip} moves every label to the next class cyclically. \textbf{Partial 50} and \textbf{stealth 25} apply that flip to each label with probability 0.50 or 0.25. A sixth condition, \textbf{inflated counts with flipped labels}, sits outside the count assumption on purpose: all labels are flipped, then the matrices, sample count, and pre-flip class counts are multiplied by five. Any detection there comes from the label check, not the count. Beside it I test \textbf{count $\times5$ alone}: correct features and labels, with matrices and counts multiplied by five.

Three further attacks go after the Gram matrix. The rank-one attack sets $A_i=vv^{\mathsf T}$ for $v$ the square root of the correct diagonal. The indefinite attack keeps that diagonal but puts every off-diagonal at the negative Cauchy bound. Both keep $B_i$ and the counts correct. The fabricated-Gram attack was designed against an earlier version of the defence, the one with feasibility, PSD, and the $B$ check but without the correlation check. Colluding clients try nine PSD candidates: the correct Gram matrix, signed rank-one matrices aimed at discriminative directions, a diagonal matrix, an aligned rank-one matrix plus a diagonal remainder, sign congruence, and congruence rescaling of the correct Gram matrix, which preserves its correlations. Candidates mostly use boundary labels, $(1-\alpha)B_i$ plus $\alpha$ times flipped $B_i$, where $\alpha$ on a 0.01 grid maximises $\alpha$ times the mean faulty weight in a $B$-check simulation; one signed candidate keeps correct $B_i$.

Both candidate searches in this paper use the same selection rule. The colluding clients jointly keep the candidate that maximises the correct-training one-hot proxy $\operatorname{tr}(W^{\mathsf T}A_hW)-2\operatorname{tr}(W^{\mathsf T}B_h)$, where $A_h,B_h$ are the correct clients' sums and $W$ is the column-normalised simulated defended solution. No test data enter the choice.

The adaptive attack against the full base method has 21 candidates: the correct Gram matrix; interpolations toward diagonal, signed rank-one, amplified, and sign-congruence matrices at four levels; two correlation copies, taking the correlation structure of another correct client or of the pooled correct clients and rescaling it to the attacker's diagonal; and diagonal or signed rank-one matrices with correct $B_i$. Boundary labels were not re-optimised against the correlation check. Selection simulates the feasibility, $A$, and $B$ logic on training statistics only, with PSD skipped because the candidates are constructed PSD; the chosen candidate then faces the actual checks. Adaptive searches were run only at ten clients and 20\% faulty. A separate joint-aware attacker, built after the joint layer, is described with its results in Section~\ref{sec:jointresults}.

Simulated sensor shift is not an attack, and I treat it separately. Labels stay correct throughout. Shifts are applied to raw training series before MiniRocket, using the unshifted split's shared biases and an unshifted test set: gain, linear drift, additive noise, and a circular time roll. Mild means gain about 0.80 to 1.25, drift up to 0.5 global standard deviations, noise 0.10, and roll up to 2\% of length. Strong means gain about 0.50 to 2.00, drift up to 1.5, noise 0.30, and roll up to 5\%. The levels were frozen in advance; constant offset is excluded because the kernels sum to zero. Either all clients shift, or an honest 20\% minority does.

\subsection{Baselines and ablations}

The oracle removes the faulty clients. It is a reference, not a ceiling, since partly correct clients can still contain useful data, and a few results below sit slightly above it for exactly that reason.

Krum and DnC are adaptations to sufficient statistics, and adaptations can always be argued with, so here is exactly what was done. Their summary vector contains $\operatorname{diag}(A_i)/n_i$ and $B_i/n_i$, sampled to 10,000 coordinates with seed 12345 if longer. Multi-Krum sums distances to the $N-m-2$ nearest neighbours and keeps $N-m$ clients. DnC is the one-iteration, $c=1$ adaptation of Shejwalkar and Houmansadr \cite{shejwalkar2021manipulating}: centre the vectors, project onto the leading right singular vector, and remove the $m$ largest squared projections. DnC-full samples 10,000 coordinates from the upper triangle of $A_i/n_i$ and from $B_i/n_i$, so unlike DnC it can see Gram off-diagonals. In all three cases, the survivors' statistics are summed.

On identical splits, clipping caps each per-sample joint Frobenius norm at the client median. Normalisation averages $A_i/n_i$ and $B_i/n_i$ and rescales by the total claimed count. The coordinate median, trimmed mean ($m$ values trimmed per coordinate), and Weiszfeld geometric median use the same rescaling. Only the trimmed mean, Krum, and DnC receive the true faulty count. The ablations are ``no $A$ check'' and ``$A$ check only'', both keeping feasibility and PSD.

\begin{table*}[t]
\caption{Confirmatory 21 datasets, ten clients, five seeds, 20\% faulty; IID and non-IID ($\beta=0.5$) averaged, except the severe column ($\beta=0.1$). The five in-assumption conditions are primary. The frozen six add inflated counts with flipped labels, outside the authenticated-count assumption. Fabricated Gram was designed against the version without the correlation check; full adaptive against the final base method. Dashes were not run.}
\label{tab:main}
\centering
\small
\begin{tabular}{@{}lrrrrr@{}}
\toprule
Method & In-assumption five & Frozen six & Fabricated Gram & Full adaptive & Severe adaptive \\
\midrule
Exact sum & 57.45 & 56.10 & 59.40 & 64.06 & 56.67 \\
Clipping & 57.81 & 56.40 & -- & 64.21 & -- \\
Normalisation & 57.08 & 57.85 & -- & 63.41 & -- \\
Coordinate median & 25.64 & 25.55 & -- & 25.68 & -- \\
Trimmed mean & 27.74 & 27.45 & -- & 28.22 & -- \\
Geometric median & 57.98 & 58.65 & -- & 62.82 & -- \\
Krum adaptation & 65.63 & 63.88 & 63.52 & 63.06 & 52.23 \\
DnC & 65.45 & 63.68 & 63.65 & 62.69 & 53.13 \\
DnC-full & 65.11 & 62.66 & 67.30 & 62.34 & 54.72 \\
No $A$ check & 67.03 & 66.20 & 59.97 & 64.49 & 58.04 \\
$A$ check only & 66.14 & 63.36 & 67.30 & 64.11 & 56.67 \\
\textbf{Proposed (base)} & \textbf{66.90} & \textbf{66.09} & \textbf{67.28} & \textbf{64.41} & \textbf{57.78} \\
Oracle & 67.30 & 67.30 & 67.30 & 67.30 & 66.20 \\
\bottomrule
\end{tabular}
\end{table*}

\section{Results}

\subsection{Confirmatory datasets}

Table~\ref{tab:main} holds the main result, and the five in-assumption conditions are the ones to read first. The exact sum falls to 57.45\% there, mostly because of the Gaussian matrices. The proposed base method reaches 66.90\% accuracy and 63.40 macro-F1, against an oracle at 67.30\%. Descriptively, with no new test family, it is ahead of Krum by 1.27 points, DnC by 1.45, and DnC-full by 1.80, each on all 21 datasets, and it sits 0.40 points below the oracle. That is the headline result: close to the oracle and clearly ahead of the generic aggregators.

The frozen six-condition average is retained only for continuity with the protocol: 66.09\% and 62.57 macro-F1, ahead of Krum by 2.21 points $[1.74,2.68]$, DnC by 2.40 $[1.85,2.97]$, and DnC-full by 3.43 $[2.71,4.14]$. Those larger gaps should not be quoted without their context. They are partly driven by the out-of-assumption inflated-count cell, where the baselines collapse and the proposed method itself reaches only 62.01\% against 67.30\% for the oracle. Label detection on these small clients is also far from clean: 68.3\% of full label-flip clients are rejected, 79.5\% under partial 50, and 69.3\% under stealth 25. The accuracy holds up because downweighting and the remaining honest signal do part of the work, not because every faulty client is caught.

The extra baselines do not close the gap, although the Gaussian cell dominates their aggregates. On the five conditions the proposed method is ahead of clipping by 9.10 points, normalisation by 9.82, and the geometric median by 8.93, each on all 21 datasets. Clipping undoes pure scaling, reaching 69.18\% under scale $\times20$, and little else. A small geometric-median weight on a huge indefinite matrix still wrecks the low-eigenvalue directions, giving 26.73\% under Gaussian. The coordinate median and trimmed mean are worse than useless here: 26.50\% and 28.91\% with no attack at all, against 69.17\% exact. Coordinatewise robustness destroys the structure these statistics depend on.

The ablations explain where the protection comes from. The correlation check costs a little on the five conditions, 66.90\% against 67.03\% without it. That 0.12-point cost buys the fabricated-Gram result. Without the $A$ check the method falls to 59.97\%; with it, it reaches 67.28\% and 63.80 macro-F1, an improvement of 7.32 points $[5.10,9.62]$ on all 21 datasets, with detection rising from 5.5\% to 99.3\%. DnC-full also reaches 67.30\% here, as expected, since it sees flattened Gram coordinates. The $A$ check alone matches the oracle under fabricated Gram matrices but reaches only 66.14\% across the five, below the full method, because it cannot see most label errors. Each check covers the other's blind spot, which is the whole design in one sentence. The direct Gram attacks are also contained at 20\%: 67.08\% under the indefinite matrix, with every faulty client rejected by PSD, and 67.14\% under rank-one, against 66.16\% without the correlation check.

On statistics, a note of caution. Ten two-sided paired Wilcoxon tests, with dataset as the unit, were Holm-corrected as one family. They were fixed after the confirmatory outcomes were known, so they are not preregistered and should not be read as if they were. All main-six, fabricated-Gram against no-$A$, and adaptive comparisons had Holm $p\le0.0045$. Fabricated Gram against the oracle had $p=0.11$ with 12 of 21 ties: no detected difference, which is not the same as equivalence. The 21 datasets are also not independent. They include CricketX/Y/Z, AllGestureWiimoteX/Y/Z, an EOG pair, and a kitchen pair, so intervals and $p$-values that treat them as independent are optimistic. Grouping the obvious variants into 15 groups, descriptively and with no new tests, leaves every direction unchanged with slightly smaller magnitudes: main six $+1.91$ against Krum on 15 of 15 groups, $+2.06$ against DnC on 14 of 15, $+3.13$ against DnC-full, fabricated Gram $+6.51$ against no-$A$, and adaptive $-2.87$ against the oracle, $-7.35$ severe.

\subsection{Cost when every client is correct, and false counts}

A defence that damages honest federations is not much of a defence, so this cost matters. The proposed method loses 0.18 points IID, 0.12 non-IID, and 0.30 severe, with false rejects of 1.7\% to 2.3\% and another 3.8\% to 5.1\% downweighted. Krum and DnC lose 1.74 to 1.94 points IID and non-IID, and 3.15 and 3.77 severe, because they remove 20\% of clients by design whether those clients did anything wrong or not. Downweighting on evidence is simply cheaper than removal on a quota.

Isolated count inflation behaves exactly as the identifiability argument says it must. With correct data multiplied by five, accuracy is 68.52\%, against 68.67\% exact and 69.17\% with no inflation. Inflated clients are rejected at only 3.3\% IID, 8.1\% non-IID, and 5.2\% severe. The non-IID excess is incidental, not detection: inflation can move a class across the $n_{ic}\ge3$ gate in the $B$ check. Count-blind normalisation and the geometric median reach 69.30\% here, because ignoring counts is the right answer to this particular lie.

The real damage in the stress test comes from the flipped labels riding on the inflated counts. Inflated counts with flipped labels give 58.67\% IID with 52.4\% detection, against 48.94\% exact and 67.30\% oracle; 65.35\% non-IID with 93.8\% detection; and 57.51\% severe, 8.70 points below the oracle, with 50.5\% detection. Normalisation at 62.74\% and the geometric median at 62.91\% beat the proposed method IID in this one condition and roughly match it severe.

\subsection{Fault ratios}

\begin{figure}[t]
\centering
\includegraphics[width=\columnwidth]{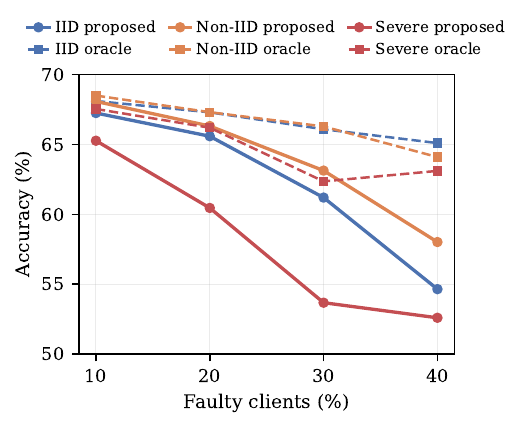}
\caption{Label flip at ten clients on the confirmatory 21 datasets, as the faulty share grows (base method only; the joint layer was not tested at these ratios). Solid lines are the proposed base method; dashed lines of the same colour are the oracle. The IID and non-IID gaps stay small at 10--20\%, but the severe-skew gap is already substantial at 20\%; all widen at 30\%, and the gap is largest at 40\%.}
\label{fig:fault}
\end{figure}

Figure~\ref{fig:fault} and Table~\ref{tab:ratios} vary the fault ratio at ten clients on the confirmatory datasets, for the base method only; the joint layer was not tested at these ratios. Accuracy decreases gradually as the faulty share grows. At 30\% IID label flip, Krum at 62.80\% and DnC at 61.26\% edge slightly above the proposed 61.20\%. At 40\% label flip, accuracy is 10.45 points below the oracle IID, 6.07 non-IID, and 10.51 severe, although it stays above Krum, DnC, and DnC-full.

Detection tells the same story. For rank-one non-IID it falls from 84.8\% at 10\% faulty to 8.1\% at 40\%, yet accuracy stays within 0.83 points of the oracle there, because the correct $B_i$ still carries signal even when the Gram matrix is wrong. Severe skew is the hard corner again. Under severe skew, rank-one at 20\% to 40\% is accuracy-wise no better than the exact sum: 65.50\%, 62.77\%, and 63.64\% against 65.62\%, 62.79\%, and 63.63\%, although rejection is nonzero at 37.1\%, 11.1\%, and 3.1\%, with further downweighting on top.

\begin{table*}[t]
\caption{Fault ratios at ten clients, confirmatory 21, five seeds. Cells are proposed (base) / oracle accuracy. Adaptive attacks were not run at these ratios.}
\label{tab:ratios}
\centering
\small
\begin{tabular}{@{}llrrrr@{}}
\toprule
Attack & Data & 10\% & 20\% & 30\% & 40\% \\
\midrule
Label flip & IID & 67.25 / 68.11 & 65.59 / 67.30 & 61.20 / 66.09 & 54.65 / 65.10 \\
& Non-IID & 68.08 / 68.50 & 66.32 / 67.31 & 63.13 / 66.29 & 58.02 / 64.10 \\
& Severe & 65.27 / 67.54 & 60.46 / 66.20 & 53.68 / 62.36 & 52.60 / 63.11 \\
Rank-one $A$ & IID & 68.03 / 68.11 & 67.32 / 67.30 & 65.78 / 66.09 & 64.63 / 65.10 \\
& Non-IID & 68.25 / 68.50 & 66.95 / 67.31 & 65.65 / 66.29 & 63.26 / 64.10 \\
& Severe & 67.30 / 67.54 & 65.50 / 66.20 & 62.77 / 62.36 & 63.64 / 63.11 \\
\bottomrule
\end{tabular}
\end{table*}

\subsection{Simulated sensor shift}

The frozen shift levels are destructive to the classifier itself, and that has to be said first. Unshifted IID exact accuracy of 69.09\% falls to 54.32\% mild-all and 45.82\% strong-all even with the exact sum and no defence at all. Against that background, the defence itself adds almost no cost when all clients shift together: $-0.18$ points mild IID, $-0.13$ strong IID, and $-0.07$ strong non-IID against the shifted exact sum, because the references shift too and nobody looks like an outlier.

For a strongly shifted honest minority (base method only), the results are as follows. IID, 96.7\% of the shifted clients are rejected, and accuracy is 67.21\%, against 68.03\% exact and 67.30\% clean-only. Non-IID, 65.7\% are rejected and 18.6\% downweighted, at 67.74\% against 67.78\% exact.

\subsection{The adaptive attacker against the base method}

Given full knowledge of the checks, the attacker mostly stops fabricating and starts copying. Across 315 confirmatory choices, including severe conditions, it chooses the pooled correlation structure in 127, another client's correlation structure in 110, and an amplified correct Gram matrix in 77 (76 at full strength, one partial). Only one choice, a diagonal matrix with correct $B_i$, falls outside those families. Copied correlations look like honest correlations because they are honest correlations. The $A$ check, which was built to catch fabrication, has little to say about imitation.

Accuracy falls to 64.41\%, macro-F1 61.03, which is 2.89 points below the oracle, interval $[-3.63,-2.19]$, with detection of only 11.0\%. The method is still above Krum, DnC, and DnC-full, and the no-$A$ version is slightly higher at 64.49\%, which is not surprising because the attack was selected against the full defence. Clipping is close, at 64.21\%, a difference of only $+0.20$ $[-0.14,0.53]$. That closeness is informative rather than embarrassing: an attacker optimised against the final defence keeps its statistics plausible, so even the exact sum is at 64.06\%. There is little left for any aggregator to grab onto.

Severe label skew is much harder. The proposed method reaches 57.78\% against 66.20\% for the oracle, a gap of 8.43 points. Boundary labels alone already reduce accuracy to 61.00\%, so part of the loss is label poison that is genuinely hard to separate from honest heterogeneity. Copied correlation structure adds the rest. Krum and DnC-full are lower, at 52.23\% and 54.72\%; the extra baselines, clipping included, were not run severe, so the clipping closeness above is an IID and non-IID statement only. The joint layer below was added to strengthen this part of the defence.

\subsection{The joint layer on further untouched data}
\label{sec:jointresults}

\begin{figure}[t]
\centering
\includegraphics[width=\columnwidth]{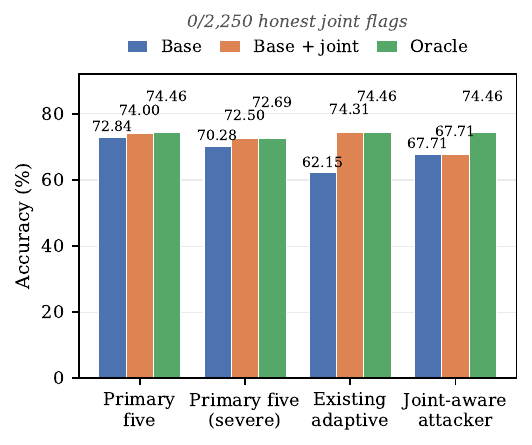}
\caption{The joint layer on 15 further untouched datasets (ten clients, five seeds, 20\% faulty). It lifts the primary five attacks close to the oracle and flags no honest client. The existing adaptive attacker was not joint- or count-aware, while the joint-aware attacker on the right was designed for the new layer.}
\label{fig:joint}
\end{figure}

The joint layer was evaluated separately, on the 15 untouched datasets described earlier, so that the confirmatory, fault-ratio, and shift evidence above remains base-method evidence and is not quietly re-attributed to it. Figure~\ref{fig:joint} summarises what happened.

First, the honest cost. No honest client was joint-flagged: 0 out of 2,250, and honest accuracy was identical with and without the layer. That matters for a hard-rejection rule.

On the primary five attacks, IID and non-IID, base + joint reached 74.00\% accuracy and 72.44 macro-F1, up from 72.84\% and 71.19 for the base method, against a 74.46\% oracle. That is a gain of $+1.16$ points $[0.44,2.04]$, with 11 wins and 4 losses, and ahead of Krum, DnC, and DnC-full on all 15 datasets. Under severe skew it reached 72.50\%, from 70.28\%, against 72.69\% for the oracle. It is worth saying which part of the layer did the work: label attacks were caught mainly by the authenticated class-count bound and the Schur slack, not by the range condition. The count bound deserves credit beside the slack.

Against the existing adaptive attacker, accuracy improved from 62.15\% to 74.31\%, and severe from 58.50\% to 72.51\%. That attacker was not designed for the joint or count constraints, so this result shows that the earlier attack is caught by the new layer.

A new attacker was also built specifically for the joint layer. Knowing the exact defence, the tolerances, the honest matrices and counts, and its own data, two colluding clients chose among 47 frozen candidates: exact count-preserving relabellings, soft count-exact $B$, genuine bounded synthetic rows, resampling, $A$ interpolations, and slack added energy, with no test data. Base + joint reached 67.71\%, exactly the base method's accuracy, 6.75 points below the 74.46\% oracle $[-9.58,-4.21]$, with no joint flags IID and non-IID. Severe, it reached 67.34\% against 72.69\%. The joint layer is therefore a real strengthening against count-changing and fabricated statistics. As implemented, it cost a mean of 0.328 s per client.

\subsection{The LOCO layer against aware attackers}
\label{sec:locoresults}

The LOCO layer was first tested on the 24 development datasets against the joint-aware attacker. It improved IID and non-IID accuracy from 73.21\% to 74.72\%, close to the 74.94\% oracle, while the honest cost was 0.04 points IID, 0.16 non-IID, and 0.56 under severe skew. A stronger attacker was then given the LOCO score, rule, thresholds, honest matrices, and counts, and chose among 51 frozen candidates by simulating the full defence. To pass LOCO, it mostly had to use ambiguous or low-leverage relabellings. Accuracy was 75.22\% with LOCO and 75.24\% without it, against a 74.94\% oracle: the attacker could no longer create the earlier damage without exposing itself. This is a deterrence effect, and I report it as such rather than as a further accuracy gain.

\begin{figure}[t]
\centering
\includegraphics[width=\columnwidth]{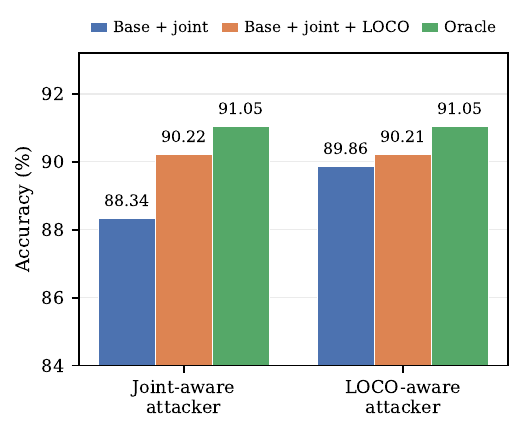}
\caption{LOCO on eight untouched datasets with both IID and non-IID partitions. It closes most of the remaining gap to the oracle against the joint-aware attacker and gives a smaller measured improvement against the bounded LOCO-aware attacker search.}
\label{fig:loco}
\end{figure}

The final LOCO test used all 14 never-used UCR datasets with 100 to 249 training series, fixed by a metadata-only rule before outcomes: ECG200, FreezerRegularTrain, GestureMidAirD1, D2 and D3, GunPointAgeSpan, GunPointMaleVersusFemale, GunPointOldVersusYoung, Ham, PigAirwayPressure, PigArtPressure, PigCVP, PowerCons, and WormsTwoClass. Under the pre-stated partition-failure rule, splits that could not be formed were skipped rather than repaired: the Gesture trio has no IID partition, the Pig trio is severe-only, and ECG200 and Ham have no severe partition. The primary strict subset is therefore the eight datasets with both IID and non-IID partitions (ECG200, FreezerRegularTrain, the three GunPoint datasets, Ham, PowerCons, and WormsTwoClass); the other six enter only the distribution-specific and severe results reported in the text and in Future Work. The Gesture, GunPoint, and Pig trios are related dataset families, and WormsTwoClass is a variant of the previously used Worms, so the 14 are not 14 independent problems. Table~\ref{tab:loco} and Figure~\ref{fig:loco} summarise that subset. Against the joint-aware attacker, LOCO improved accuracy from 88.34\% to 90.22\%, a gain of $+1.88$ points [0.80, 3.00], with six wins in eight datasets and a 91.05\% oracle. Against the LOCO-aware attacker, accuracy improved from 89.86\% to 90.21\%, a gain of $+0.35$ points [0.09, 0.65], again with six wins in eight. That is a measured improvement against this bounded, defence-aware search, and the development result above shows the attacker also had to weaken its attack to pass; neither result shows robustness against arbitrary adaptive attackers, and a stronger optimiser could do better against the defence. The honest cost on the untouched test was 0.01 points IID and 0.15 points non-IID.

\begin{table}[t]
\caption{LOCO on the strict untouched subset: eight never-used datasets with both IID and non-IID partitions, ten clients, five seeds, 20\% faulty. Accuracy (\%).}
\label{tab:loco}
\centering
\small
\begin{tabular}{@{}lrrr@{}}
\toprule
Attacker & Base + joint & + LOCO & Oracle \\
\midrule
Joint-aware & 88.34 & 90.22 & 91.05 \\
LOCO-aware & 89.86 & 90.21 & 91.05 \\
\bottomrule
\end{tabular}
\end{table}

\subsection{Scope: larger federations}

Does the finished defence still work when the federation grows? This check reused the 12 large seen development datasets, three seeds, 20\% faulty, under a frozen size rule of at least 20 training samples per client on average. That gives all 12 datasets at $N=20$ and $N=50$, and only Crop, ElectricDevices, FordA, and FordB at $N=100$. Non-IID is $\beta=0.5$ at $N=20$ and a milder $\beta=2.0$ at $N=50$ and $N=100$, because the same skew at larger $N$ would leave many clients nearly empty. Table~\ref{tab:scale} reports base and base + joint side by side, and Figure~\ref{fig:scope}(a) plots the non-IID label-flip gap to the oracle.

The joint layer again flagged no honest client: 0/1,440 at $N=20$, 0/3,600 at $N=50$, and 0/2,400 at $N=100$. Honest cost stayed at or below 0.04 points everywhere. Under non-IID label flip, base + joint reached 88.36\% at $N=20$ (base 88.16\%, Krum 80.77\%, DnC 80.27\%, oracle 88.39\%), 88.61\% at $N=50$ (base 88.50\%, Krum 85.61\%, DnC 85.15\%, oracle 88.66\%), and 80.60\% at $N=100$ (base 80.53\%, Krum 76.59\%, DnC 76.27\%, oracle 80.62\%). Under label skew, the joint defence stayed close to the oracle at every size tested. The generic aggregators fell well behind. Rank-one and scale attacks with the joint layer were likewise at or near the oracle at all three sizes.

IID label flip at larger $N$ is closer, and the joint layer improves the base result there. At $N=20$ the three are effectively tied (base 88.70\%, base + joint 88.67\%, Krum 88.69\%, DnC 88.67\%, oracle 88.69\%). At $N=50$, DnC at 88.48\% and Krum at 88.42\% are ahead of base + joint at 88.34\%, though the joint layer improves on the base method's 88.23\%. At $N=100$, DnC at 80.50\% is ahead of base + joint at 80.36\%, with Krum at 80.18\%, the base method at 80.08\%, and the oracle at 80.44\%. False rejects with the base method were 0.2\% to 1.5\% in these runs. The defence held up in larger federations in this scope check. Because these are seen development datasets, this is evidence that the frozen defence travels to larger $N$, not independent confirmation of the headline result.

\begin{table*}[t]
\caption{Larger federations on seen development data, three seeds, 20\% faulty ($N=20,50$: 12 datasets; $N=100$: 4; non-IID $\beta=0.5$, then 2.0). Honest is base + joint / exact; joint honest flags were 0/1,440, 0/3,600, and 0/2,400 at $N=20$, 50, and 100. Rank-one / scale are base + joint.}
\label{tab:scale}
\centering
\small
\begin{tabular}{@{}llrrrrrrr@{}}
\toprule
$N$ & Data & Honest & Label flip (base) & Label flip (base + joint) & Krum & DnC & Oracle & Rank-one / scale (joint) \\
\midrule
20 & IID & 88.98 / 89.02 & 88.70 & 88.67 & 88.69 & 88.67 & 88.69 & 88.67 / 88.67 \\
20 & Non-IID & 88.99 / 89.03 & 88.16 & 88.36 & 80.77 & 80.27 & 88.39 & 88.36 / 88.36 \\
50 & IID & 89.00 / 89.00 & 88.23 & 88.34 & 88.42 & 88.48 & 88.62 & 88.59 / 88.60 \\
50 & Non-IID & 88.98 / 89.01 & 88.50 & 88.61 & 85.61 & 85.15 & 88.66 & 88.62 / 88.62 \\
100 & IID & 80.83 / 80.83 & 80.08 & 80.36 & 80.18 & 80.50 & 80.44 & 80.46 / 80.46 \\
100 & Non-IID & 80.89 / 80.91 & 80.53 & 80.60 & 76.59 & 76.27 & 80.62 & 80.64 / 80.64 \\
\bottomrule
\end{tabular}
\end{table*}

\subsection{Scope: multivariate features}
\label{sec:multivariate}

The last scope check changes the features rather than the federation. Everything else stayed frozen. The wording matters here, so I will be precise: this is the same defence applied to MiniRocketMultivariate features. It is not a reproduction of the authors' multivariate MiniFed2RC, whose exact construction is unverified and whose official code is univariate only.

The datasets are 14 from the UEA Multivariate Time Series Classification Archive \cite{bagnall2018uea}, taken from the TSML Archive as individual Zenodo records under CC-BY-4.0 licences: ArticularyWordRecognition, Cricket, Epilepsy, EthanolConcentration, FingerMovements, HandMovementDirection, Handwriting, Libras, LSST, NATOPS, RacketSports, SelfRegulationSCP1, SelfRegulationSCP2, and UWaveGestureLibrary. They were fixed by a size and shape rule before any outcome was seen, with no substitution. Features are raw values with no channel standardisation, $K$ stays at 924, client biases are averaged as before, and $\lambda=1$. Runs use ten clients, five seeds, IID and non-IID ($\beta=0.5$), and 20\% faulty clients, under honest, label-flip, rank-one, and scale conditions. A pre-stated partition-failure rule skipped splits that could not be formed: Handwriting and Cricket failed to partition IID at every seed, so the IID means cover 12 datasets and the non-IID means all 14. Those failures are recorded, not repaired or replaced.

\begin{figure*}[t]
\centering
\includegraphics[width=0.98\textwidth]{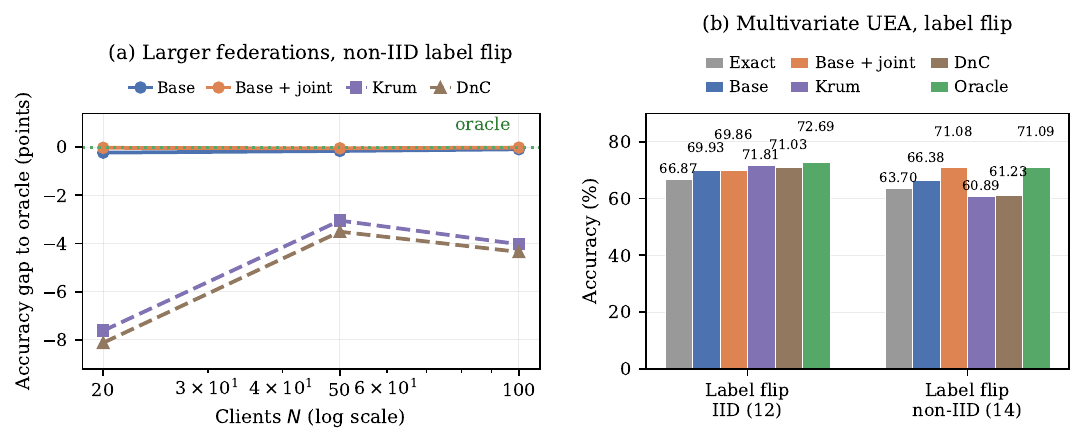}
\caption{Scope checks with the defence and thresholds frozen. (a) Larger federations on seen development data: non-IID label-flip accuracy as a gap to the oracle. Base + joint stays within a few hundredths of a point of the oracle at $N=20$, 50, and 100, while Krum and DnC fall several points behind. (b) Multivariate UEA label flip: base + joint is close to the oracle non-IID (71.08\% against 71.09\%), but Krum is ahead IID (71.81\% against 69.86\%). Numbers in brackets are the dataset counts after the pre-stated partition-failure rule.}
\label{fig:scope}
\end{figure*}

Table~\ref{tab:multivariate} and Figure~\ref{fig:scope}(b) give the results. The joint layer again flagged no honest client, 0/1,300, and the honest cost was small: exact 73.71\% against base + joint 73.63\% IID, and 72.48\% against 72.41\% non-IID, a cost of 0.07 to 0.08 points.

Label flip splits by distribution, and both halves should be reported; the comparison is descriptive, not like-for-like, because the IID means cover 12 datasets and the non-IID means 14. Non-IID, adding the joint layer accounts for the gain from the base method's 66.38\% to 71.08\% for base + joint, against a 71.09\% oracle and 63.70\% exact, with Krum at 60.89\% and DnC at 61.23\%; which joint sub-check dominates there was not measured. IID, base + joint reaches 69.86\%, close to the base method's 69.93\%, while Krum reaches 71.81\% and DnC 71.03\%, against a 72.69\% oracle and 66.87\% exact. Krum is ahead in that IID condition.

The Gram attacks, by contrast, are contained in both distributions. Under rank-one, base + joint reached 72.67\% IID against a 72.69\% oracle, and 71.08\% non-IID against 71.09\%. Under scale it was also close to the oracle, 72.67\% IID and 71.08\% non-IID. The same checks worked on multivariate features too, with no honest joint flags and a small honest cost.

\begin{table*}[t]
\caption{Multivariate scope check: same defence on MiniRocketMultivariate features, 14 UEA datasets (CC-BY-4.0), ten clients, five seeds, 20\% faulty. Handwriting and Cricket could not be partitioned IID at any seed and were skipped under the frozen rule, so IID means cover 12 datasets and non-IID means 14. Honest joint flags were 0/1,300.}
\label{tab:multivariate}
\centering
\small
\begin{tabular}{@{}llrrrrrr@{}}
\toprule
Condition & Data & Exact & Base & Base + joint & Krum & DnC & Oracle \\
\midrule
Honest & IID & 73.71 & 73.63 & 73.63 & 73.12 & 72.86 & 73.71 \\
& Non-IID & 72.48 & 72.41 & 72.41 & 70.71 & 71.36 & 72.48 \\
Label flip & IID & 66.87 & 69.93 & 69.86 & 71.81 & 71.03 & 72.69 \\
& Non-IID & 63.70 & 66.38 & 71.08 & 60.89 & 61.23 & 71.09 \\
Rank-one $A$ & IID & 67.86 & 72.68 & 72.67 & 67.35 & 66.99 & 72.69 \\
& Non-IID & 67.39 & 69.50 & 71.08 & 65.59 & 66.20 & 71.09 \\
Scale & IID & 72.44 & 72.67 & 72.67 & 72.69 & 72.69 & 72.69 \\
& Non-IID & 71.54 & 71.08 & 71.08 & 71.09 & 71.09 & 71.09 \\
\bottomrule
\end{tabular}
\end{table*}

\subsection{Development datasets, communication, and compute}

For completeness, the 24 development datasets show the same secondary pattern for the base method, without the joint layer, as the confirmatory ones: main six 74.59\% against 71.46\% Krum, 71.37\% DnC, and 74.94\% oracle; fabricated Gram 74.92\% against 71.25\% without the correlation check; adaptive 74.25\%, and 69.24\% severe; no-attack cost 0.05 to 0.16 points. These numbers guided the design, so they are supporting evidence only.

The defence adds no client upload: 6,904,216 bytes per client in float64 at $K=924$, $C=10$, exactly as without it. The cost lands on the server. In one-thread in-run timings, feasibility and PSD took 1.73 s at $N=10$ rising to 12.72 s at $N=100$, and the $B$ and $A$ checks took 0.046 to 6.050 s per aggregation, dominated at $N=100$ by leave-one-out medians in this unoptimised implementation. The joint layer added a mean of 0.328 s per client in its untouched-data test. Dense PSD and joint eigendecompositions cost $O(K^3)$ per client, which is cheap at $K=924$ and would not be cheap at much larger $K$.

\section{Discussion}

The results point to one main idea: ridge statistics carry structure that a generic robust aggregator does not use. Feasibility and PSD remove matrices that bounded features cannot produce. Class means expose many label attacks. Gram correlations expose fabricated geometry. The joint layer then checks whether $A$ and $B$ can belong to the same dataset under the enrolled class counts. Each layer covers a different route into the sum, and the ablations show that removing one weakens a different part of the defence.

LOCO adds the missing label-agreement question. Its value is clearest against plausible count-preserving statistics: on untouched IID and non-IID data it recovered most of the remaining oracle gap, and a LOCO-aware attacker had to weaken its attack to pass on development data, with a smaller measured gain on untouched data. That is evidence against the tested bounded attacker searches, not a guarantee against arbitrary adaptive attackers. The honest cost is also small in IID and non-IID settings. The base check loses only 0.12 to 0.30 points with no faulty clients on the confirmatory datasets, while the joint layer produced no honest flags in its untouched, larger-federation, or multivariate tests. Downweighting moderate evidence, instead of removing a fixed share of clients, is part of why the honest cost stayed low. The method also gives a reason for every decision, which makes the server's action easier to inspect.

\section{Future Work}

Several directions can extend this work. First, stronger defences against aware attackers who preserve the enrolled counts and send plausible statistics are still needed. LOCO reduced this damage on untouched IID and non-IID data, but severe skew with very small, many-class clients is still difficult: on the full untouched LOCO test, the severe honest cost was 5.72 points, driven mainly by three 52-class Pig datasets with 104 training series, and severe LOCO-aware accuracy fell by 6.04 points relative to base + joint. Tiny severe clients need better handling. Second, practical ways to verify enrolment counts deserve study, because count inflation cannot be detected from the reported statistics and counts alone. Third, combining statistics-aware checks with secure aggregation or another privacy mechanism would broaden the settings where the method can be used, since the server currently sees individual plaintext matrices. Fourth, protection at high fault ratios, including the 40\% label-flip condition studied here, can be strengthened further. Finally, future methods should better distinguish faulty clients from a strongly shifted honest minority, which the base method mostly rejects, so that minority domains can be preserved.

\section{Conclusion}

The idea behind this paper is simple. Before adding up a client's statistics, ask whether they could exist, whether the two matrices fit together under the enrolled counts, whether they resemble what the other clients sent, and whether the client's labels agree with the other eligible clients. Feasibility rejects impossible matrices, class means expose many label attacks, Gram correlations expose fabricated geometry, the joint layer checks the fit between $A$ and $B$, and LOCO checks label agreement without extra client communication.

On untouched UCR datasets, the base check reached 66.90\% across the five primary attack conditions against 67.30\% for the oracle, and lost at most 0.30 points when no client was faulty. The joint layer improved the primary five attacks from 72.84\% to 74.00\% on 15 further untouched datasets, with no honest joint flags. Adding LOCO improved the untouched joint-aware-attacker result from 88.34\% to 90.22\% and the LOCO-aware-attacker result from 89.86\% to 90.21\%, against a 91.05\% oracle. In scope checks with the defence frozen, it also stayed near the oracle at 20, 50, and 100 clients under non-IID label flip on seen development data and on multivariate UEA features, where non-IID label flip reached 71.08\% against a 71.09\% oracle.

These results hold in the stated setting: enrolment counts are authenticated, and the server inspects individual plaintext statistics rather than hidden contributions, so this is not a privacy-preserving secure-aggregation method. Within that setting, checking the statistics before the sum gives fault tolerance with a recorded reason for each decision for one-shot federated ridge classification.

\section*{Code and Data Availability}
Code is available at:

{\small\url{https://github.com/NanaSam0743/fed2rc-statistics-fault-check}}

Univariate experiments use the UCR Time Series Archive \cite{dau2019ucr}. Multivariate experiments use the UEA Multivariate Time Series Classification Archive \cite{bagnall2018uea}, via the TSML Archive, with the individual dataset records distributed under CC-BY-4.0 licences; only derived results are reported here.

\section*{AI Use Statement}
AI assistance was used under the author's direction for code implementation, running and analysing experiments, organising the literature, and drafting and polishing the manuscript. The research decisions, interpretation, and scientific claims remain the author's responsibility. No AI system is listed as an author.

\IEEEtriggeratref{14}
{\sloppy
\bibliographystyle{IEEEtran}
\bibliography{references}
}

\end{document}